\documentclass[sigconf]{acmart}
\copyrightyear{2026}
\acmYear{2026}
\setcopyright{cc}
\setcctype{by-nc-nd}
\acmConference[SA Technical Communications '26]{SIGGRAPH Asia 2026 Technical Communications}{December 01--04, 2026}{Kuala Lumpur, Malaysia}
\acmBooktitle{SIGGRAPH Asia 2026 Technical Communications (SA Technical Communications '26), December 01--04, 2026, Kuala Lumpur, Malaysia}
\acmDOI{10.1145/3829339.3847825}
\acmISBN{979-8-4007-2841-9/2026/12}

\begin{document}

\title{Correspondence-Preserving B\'ezier Splines for Editable Video Rotoscoping}

\author{Laszlo Rikker}
\email{lrik@dneg.com}
\orcid{0009-0005-2469-3440}
\affiliation{%
  \institution{DNEG / BRAHMA AI}
  \city{London}
  \country{United Kingdom}}
\author{Yijie Guo}
\email{eguo@dneg.com}
\orcid{0000-0003-0074-4491}
\affiliation{%
  \institution{DNEG}
  \city{Toronto}
  \country{Canada}}
\author{Yue Wang}
\email{elwa@dneg.com}
\orcid{0009-0009-8907-9408}
\affiliation{%
  \institution{DNEG}
  \city{Toronto}
  \country{Canada}}
\author{Olivier Brochu Dufour}
\email{obdu@dneg.com}
\orcid{0000-0002-6654-5770}
\affiliation{%
  \institution{DNEG}
  \city{Montreal}
  \country{Canada}}

\renewcommand{\shortauthors}{Rikker et al.}

\begin{abstract}

Modern segmentation models produce accurate video mattes, but their rasterized outputs lack the editability of spline-based representations, limiting adoption in professional rotoscoping for visual effects. We present a two-stage matte-to-spline model that converts matte sequences into temporally coherent Bézier splines. Stage A predicts a fixed, ordered set of contour anchors that remain stable across frames. Stage B completes them into editable Bézier handles conditioned on the input matte and local contour geometry. On a synthetic benchmark, our method preserves contour fidelity while substantially improving temporal stability over frame-wise fitting and differentiable vector optimization baselines.

\end{abstract}



\begin{teaserfigure}
\centering
\includegraphics[width=0.17\textwidth]{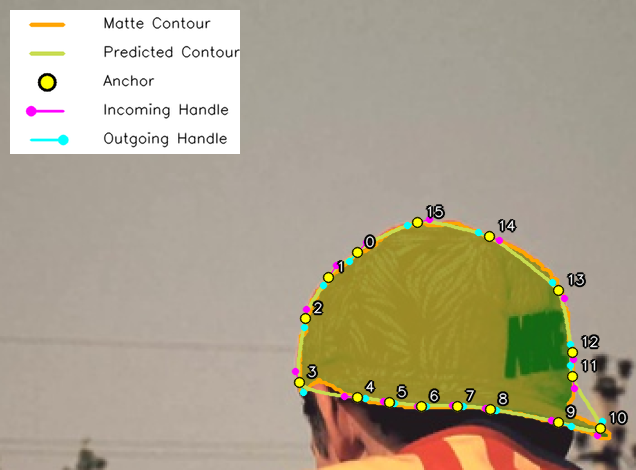}
\includegraphics[width=0.17\textwidth]{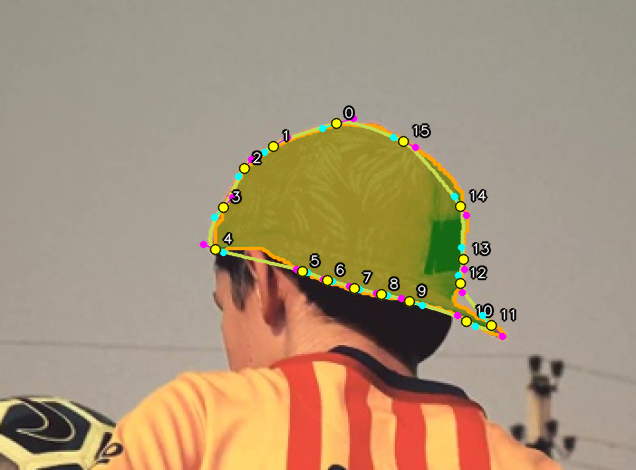}
\includegraphics[width=0.17\textwidth]{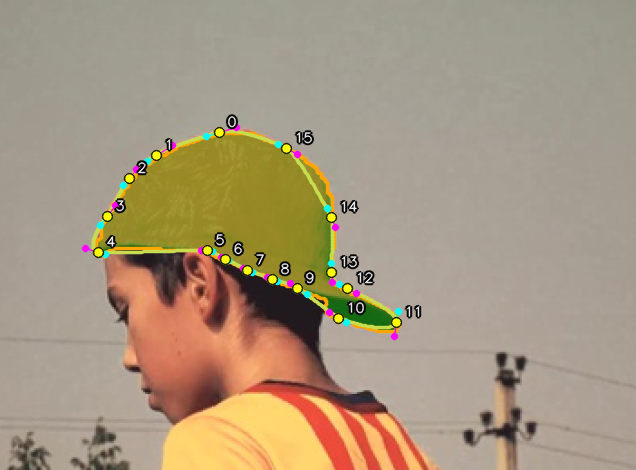}
\includegraphics[width=0.17\textwidth]{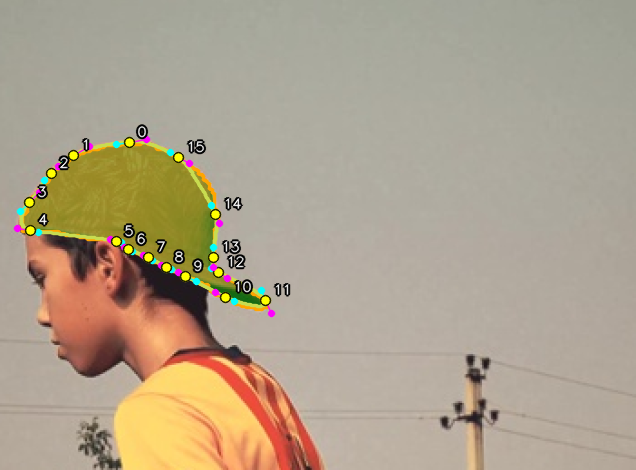}
\includegraphics[width=0.17\textwidth]{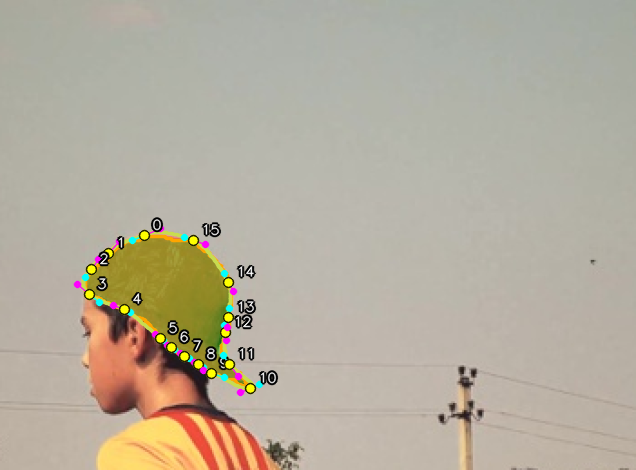}
\caption{\textbf{Overview.}
Our system predicts accurate B\'ezier splines fit to the SAM 3 segmentation masks while maintaining temporally consistent control points, resulting in an editable representation that is well suited for downstream rotoscoping refinement.
This visualization shows predicted spline control points over time. The predicted splines and anchor points are shown in yellow, incoming handles in magenta, and outgoing handles in cyan. Each predicted anchor is marked with its index. The SAM 3 contour is shown in orange. Video frames \textcopyright\ the DAVIS dataset authors \cite{davis2017}, used under the BSD 3-Clause license.}
\Description{Five consecutive video frames of a child kicking a football, each overlaid with the predicted closed B\'ezier spline, its numbered anchor points and handles, and the SAM 3 mask contour; the anchors keep the same indices and relative positions from frame to frame.}
\label{fig:demo_teaser}
\end{teaserfigure}

\maketitle

\section{Introduction}
\label{sec:introduction}

While pixel-space segmentation models have made significant strides in recent years, spline-based video rotoscoping for visual effects (VFX) production remains an under-addressed problem. Compared to rasterized segmentation mattes, parametric splines are more compact and can be edited easily by adjusting sparse keyframes. However, naively applying contour fitting to the matte boundary would result in temporally inconsistent control points, which hinder the propagation of manual edits across frames.

Our model takes a matte sequence as input and converts it into a closed chain of cubic B\'ezier segments that remains faithful to the silhouette while preserving the identity and stability of the control points over time. The input matte can be a manual rotoscoping matte or any segmentation mask such as the text-prompted Segment Anything Model 3 (SAM 3) \cite{sam3} or the semantic YOLO26 \cite{yolo26}. The model has a two-stage design: Stage A predicts a compact, ordered and temporally coherent set of contour anchors that remain stable across frames. Stage B then completes those anchors into full B\'ezier triplets using matte features and local contour descriptors. This factorization is useful in practice: anchor identity is treated as a temporal correspondence problem, while per-frame handle placement remains responsive to the current silhouette. The most important outcomes are not only raster fidelity, but also reduced jittering, fewer direction flips, and fewer keyframes per control point.

\section{Related Work}
\label{sec:related_work}

ROAM \cite{miksik2016roam} explicitly models parametric closed curves that offer direct interactive control, while earlier video-object tools combine contour tracking, appearance modeling, and user initialization to propagate boundaries through time \cite{lu2016coherent,miksik2016roam}. In neighboring annotation and segmentation work, Curve-GCN \cite{ling2019curvegcn} and Deep Snake \cite{peng2020deepsnake} show that contour-based representations can be predicted efficiently and at interactive speeds, but their primary goal is object annotation or instance segmentation rather than a temporally stable and editable spline curve. Although differentiable vector rasterizers such as DiffVG\,\cite{li2020diffvg} enable vector paths to be optimized against raster targets, they do not explicitly address control-point temporal correspondence. Polygonal point set tracking \cite{nam2021polygonal} does address correspondence: it propagates a set of contour points through RGB frames with a global--local alignment network, keeping point identities for effects such as part deformation and texture mapping. It tracks a given initial point set on color footage, however, whereas we start from a matte sequence, select the anchors and their number from the contour itself, and complete them into B\'ezier handles so that the result is directly editable as a spline.

Recent works targeting rotoscoping for film production focus on specialized use cases. Rotomation \cite{stringer2020rotomation} uses production specific assets for facial segmentation, while RotoShop \cite{ghebremusse2025rotoshop} relies on pose estimation for spline initialization and is limited to human subjects. Roto++ \cite{rotopp} accelerates the professional workflow via tracking and interpolating a learned temporally-coherent low-dimension shape manifold from input keyframes. Our model is agnostic to the matte source and benefits directly from recent segmentation models such as SAM 3 \cite{sam3}.

\section{Method}
\label{sec:method}

Stage A decides \emph{which} contour points carry the spline, returning for the whole clip a small, ordered set of anchors whose identity is consistent over time; Stage B then decides, per frame, \emph{how} the curve bends between them, completing each anchor into a cubic B\'ezier control triplet from the matte.

Given a video matte sequence of length $T$, we extract a closed object contour $C_t$ from each frame $t$. We then sample $M{=}128$ tokens at contour points $q_{t,m}$ along
$C_t$ with a curvature-weighted density $\rho$,
\begin{equation}
\rho(s)=\alpha+|\kappa_5(s)|^\beta,
\qquad
\alpha=1.0,\ \beta=1.5 \text{ (set empirically)},
\end{equation}
where $s$ is the arc-length position along the contour, and $\kappa_5(s)$ is an unsigned discrete curvature estimate computed with a local half-window of $5$ contour vertices.
 This places more samples in geometrically complex regions, so fine boundary detail is captured without superfluous control points. Each token stores its position, unit tangent, curvature at three arc-length scales, normalized contour location, a Visvalingam--Whyatt salience rank, and a temporal curvature-density cue that pools curvature from spatially proximate tokens across frames.

\begin{figure}[t]
\centering
\includegraphics[width=0.75\columnwidth]{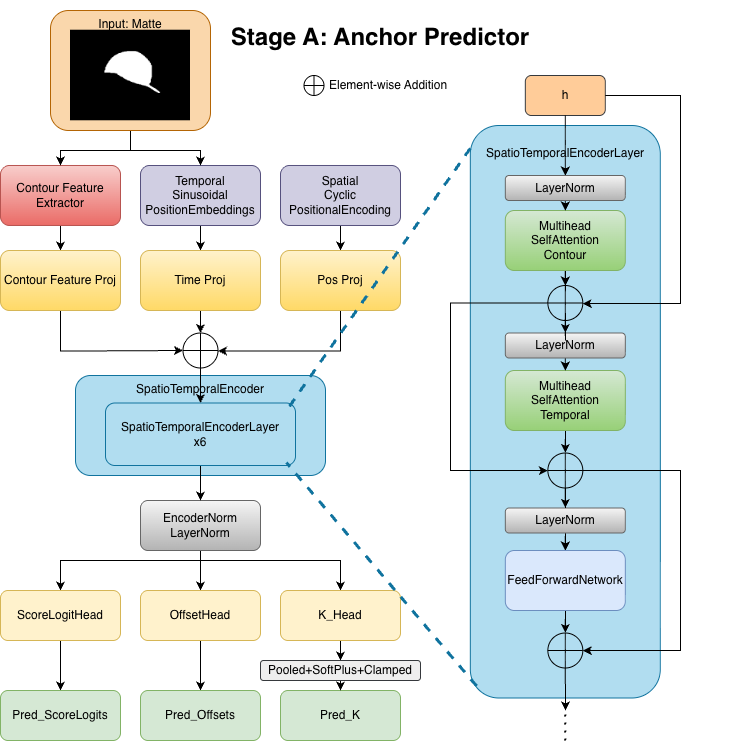}
\caption{Stage A: anchor predictor. Contour tokens are encoded by a
spatio-temporal encoder that predicts per-frame validity logits,
positional offsets, and a clip-level anchor count $K$; per-frame
top-$K$ selection and cyclic cross-frame alignment yield a shared,
ordered set of anchors.}
\Description{Block diagram of the Stage A anchor predictor: contour tokens enter a spatio-temporal encoder that outputs per-frame validity logits, positional offsets and a clip-level anchor count K; per-frame top-K selection followed by cyclic cross-frame alignment produces the shared, ordered anchor set.}
\label{fig:model_stageA}
\end{figure}

Stage A of our model, inspired by DeepSnake \cite{peng2020deepsnake}, converts the contour tokens into an ordered set of anchor slots shared by the video sequence (Fig.~\ref{fig:model_stageA}). A spatio-temporal encoder predicts per-frame validity logits and positional offsets for all contour tokens, together with a clip-level anchor count $K$ regressed from temporally pooled features (clamped to $[3,16]$). Each frame then retains its $K$ highest-scoring tokens via non-maximum suppression along contour arc length, giving the anchors $\widehat{A}_{t,k}$, $k \in \{1,\dots,K\}$:
\begin{equation}
\widehat A_{t,k}=q_{t,j_{t,k}}+\Delta_{t,j_{t,k}},
\end{equation}
where $j_{t,k}$ is the index of the token selected for slot $k$ in frame $t$ and $\Delta_{t,j_{t,k}}$ is a learned residual. The anchors $\widehat{A}_{t,k}$ are sorted by arc length within each frame and cyclically aligned across frames so that $\widehat{A}_{0,k},\dots,\widehat{A}_{T-1,k}$ tracks the same semantic point on the object boundary for all $t \in \{0,\dots,T-1\}$.

\begin{figure*}[t]
\centering
\includegraphics[width=0.90\textwidth]{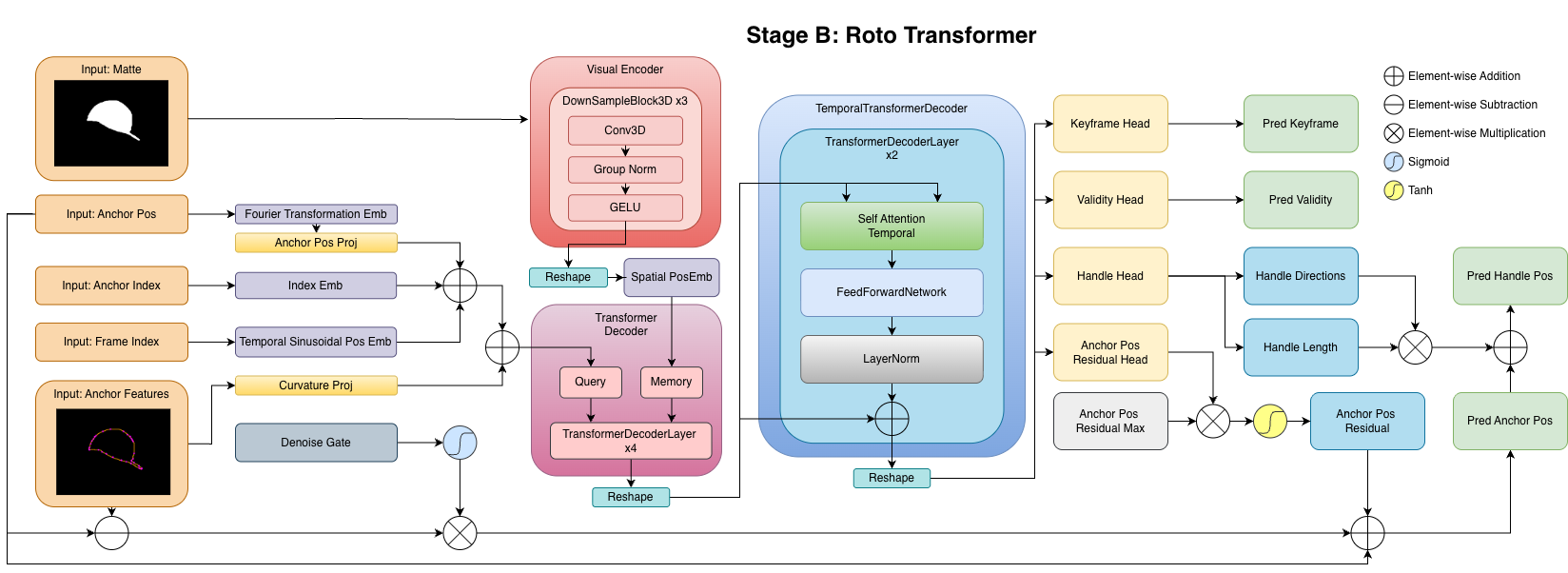}
\caption{Stage B: Roto Transformer. A 3D matte encoder extracts per-frame features that a transformer decoder queries using anchor position, slot identity, and local contour descriptors; a slot-wise temporal attention block refines each trajectory and predicts handle directions and lengths, anchor-position residuals, keyframes, and validity.}
\Description{Block diagram of the Stage B Roto Transformer: a 3D matte encoder feeds per-frame features to a transformer decoder queried with anchor positions, slot identities and local contour descriptors; a slot-wise temporal attention block refines each anchor trajectory and outputs handle directions and lengths, anchor-position residuals, keyframes and validity.}
\label{fig:model_stageB}
\end{figure*}

Next, Stage B predicts intermediate handles between the ordered anchors to complete the  set of cubic B\'ezier curve control points (Fig.~\ref{fig:model_stageB}). A 3D matte encoder extracts per-frame matte features, and a decoder queries those features using anchor position, slot identity, and the local contour descriptor attached to each anchor. A slot-wise temporal attention block then refines each anchor trajectory over the full clip to suppress frame-to-frame jitter and direction flips. For each anchor $\widehat{A}_{t,k}$ we predict two radii $r^{L}_{t,k}, r^{R}_{t,k}$ and a single direction $\theta_{t,k}$, the latter parameterized as an angular offset from the chord joining the anchor's neighboring slots. The resulting handle positions are:
\begin{equation}
\begin{split}
\widehat L_{t,k}&=\widehat A_{t,k}-r^L_{t,k}d_{t,k},
\qquad
\widehat R_{t,k}=\widehat A_{t,k}+r^R_{t,k}d_{t,k};\\
d_{t,k} &= (\cos{\theta_{t,k}}, \sin{\theta_{t,k}})
\end{split}
\end{equation}

Sharing a single direction $d_{t,k}$ between the incoming and outgoing handles enforces $G^1$ continuity at each anchor, matching the smooth, tangent-aligned splines that rotoscoping artists typically author. During training we supervise anchor selection with a positional BCE and an unbalanced Sinkhorn set loss, anchor and handle positions, a dense curve-to-curve chamfer, soft-rasterized matte reconstruction, a denoising term that pulls predicted centers onto the contour, and temporal smoothness via frame-to-frame delta matching. At inference time, only the matte sequence is required.

\section{Experiments}
\label{sec:experiments}

\paragraph{Dataset and protocol.}

Training data is fully procedural: each 16-frame clip animates a randomly instantiated shape drawn from 14 parametric archetypes  (blobs, stars, polygons, and spiky, concave, and multi-lobed variants) under one of 11 animation profiles, rasterized as a $512{\times}512$ binary matte with exact ground-truth B\'ezier control triplets. Stage A is trained on 3{,}000 such clips and Stage B on 30{,}000, with 200 and 1{,}000 held out for validation, respectively. For evaluation we synthesize a separate benchmark of 1{,}300 clips from vector assets drawn from OpenClipArt \cite{openclipart} and SVG Repo \cite{svgrepo} and transfer realistic image-plane motion using trajectories derived from Spring \cite{mehl2023spring}; since training data is procedurally generated, no evaluation geometry is ever seen during training. Because every sequence is generated by animating a single vector shape, each control point keeps its identity across frames; this provides exact correspondence supervision alongside the binary mattes and lets us measure both silhouette fidelity and the temporal stability of the recovered trajectories.

\paragraph{Baselines and Metrics.}

We compare against direct contour fitting, DiffVG, and a trained ablation of our model without the Stage B temporal transformer decoder, which isolates how much temporal consistency comes from slot-wise temporal reasoning. In addition to IoU, Hausdorff distance, and Chamfer distance, we report count variance, per-point jitter (mean frame-to-frame displacement of each corresponded anchor), direction flips (frames in which the anchor polygon's traversal orientation reverses), and keyframes per point (the number of samples retained by Ramer--Douglas--Peucker simplification \cite{douglas1973} of each anchor trajectory at tolerance $\varepsilon = 0.01$ (1\% of the image side)) as measures of temporal stability and editability. All curve-space metrics are reported in image-normalized coordinates.
\paragraph{Qualitative Results.}

Fig.~\ref{fig:demo_teaser} shows the DAVIS \cite{davis2017} \emph{kid-football} example, with the predicted anchors and B\'ezier handles overlaid on the RGB frames and the SAM 3 masks overlaid with the masks derived from the predicted splines.

\begin{figure*}[t]
\centering
\setlength{\tabcolsep}{2pt}
\begin{tabular}{@{}cccccc@{}}
 & \textbf{Frame 00} & \textbf{Frame 10} & \textbf{Frame 20} & \textbf{Frame 30} & \textbf{Frame 40} \\[2pt]
\rotatebox[origin=c]{90}{\textbf{Fixed-N}} &
\raisebox{-0.5\height}{\includegraphics[width=0.15\textwidth]{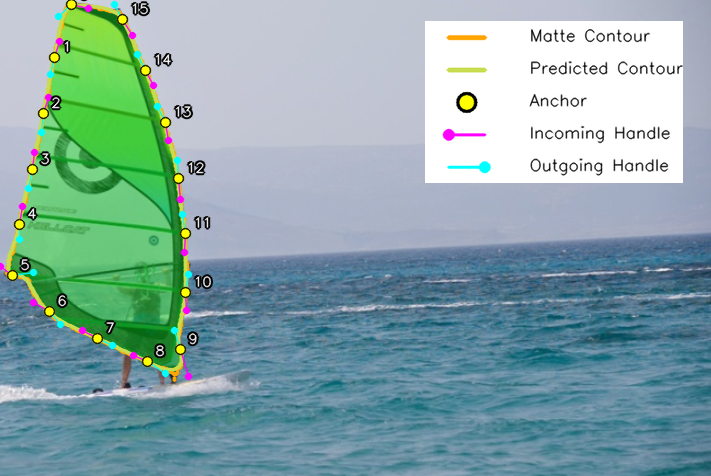}} &
\raisebox{-0.5\height}{\includegraphics[width=0.15\textwidth]{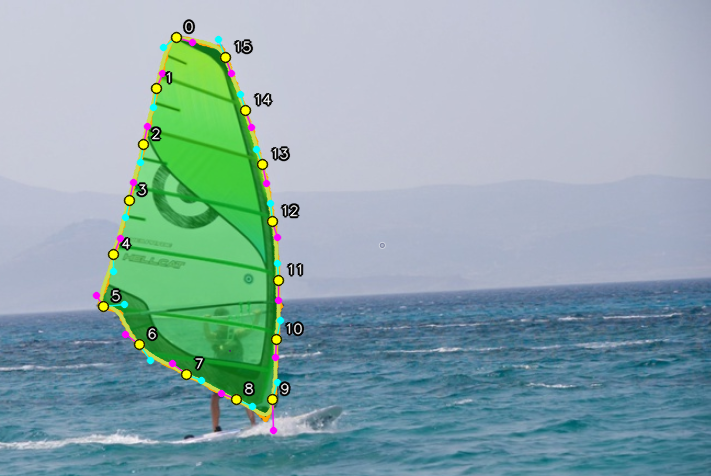}} &
\raisebox{-0.5\height}{\includegraphics[width=0.15\textwidth]{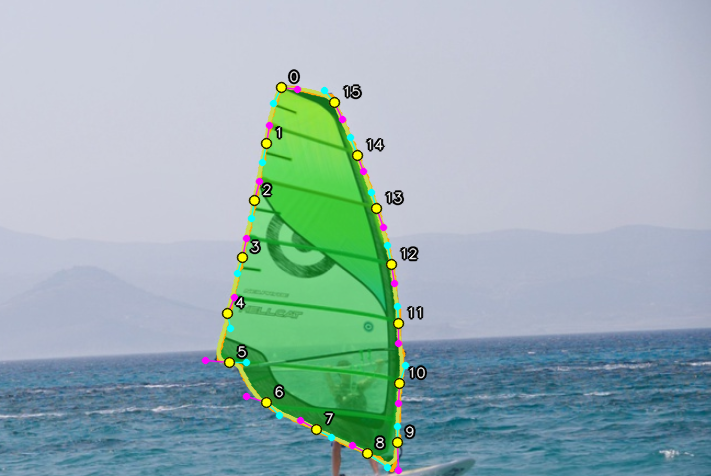}} &
\raisebox{-0.5\height}{\includegraphics[width=0.15\textwidth]{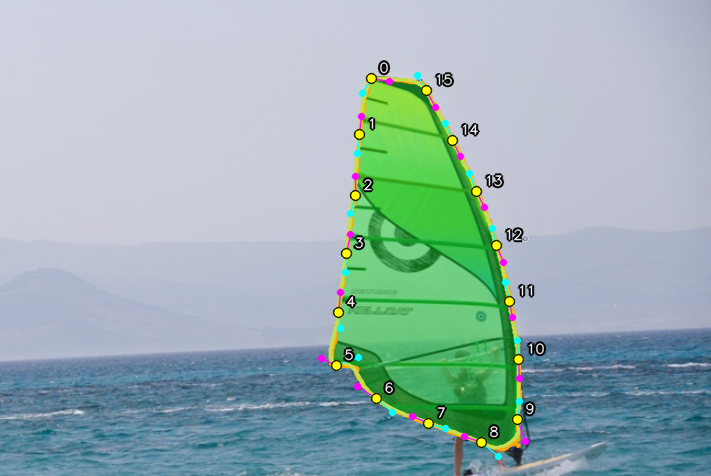}} &
\raisebox{-0.5\height}{\includegraphics[width=0.15\textwidth]{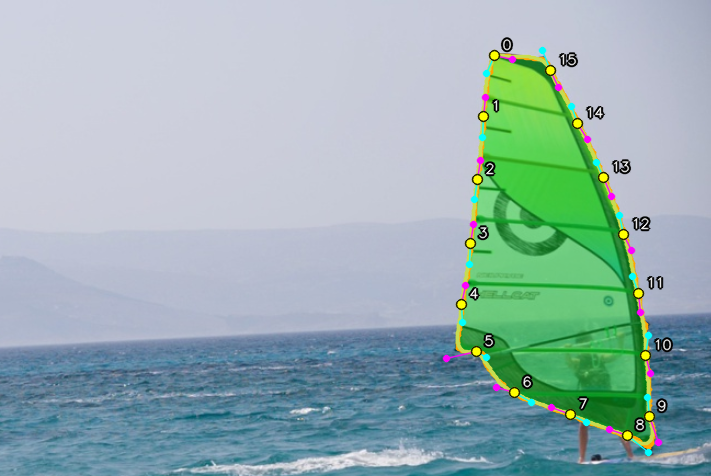}}
\\[3pt]
\rotatebox[origin=c]{90}{\textbf{DiffVG}} &
\raisebox{-0.5\height}{\includegraphics[width=0.15\textwidth]{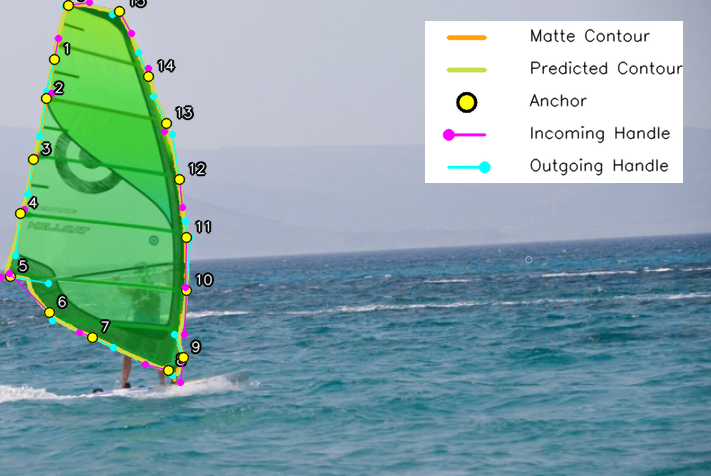}} &
\raisebox{-0.5\height}{\includegraphics[width=0.15\textwidth]{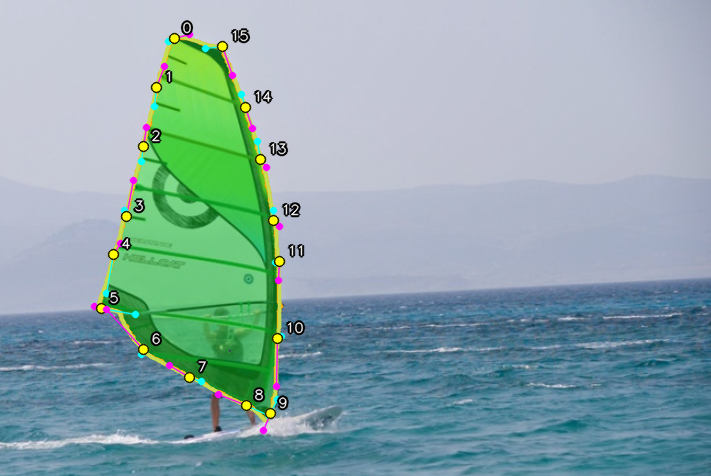}} &
\raisebox{-0.5\height}{\includegraphics[width=0.15\textwidth]{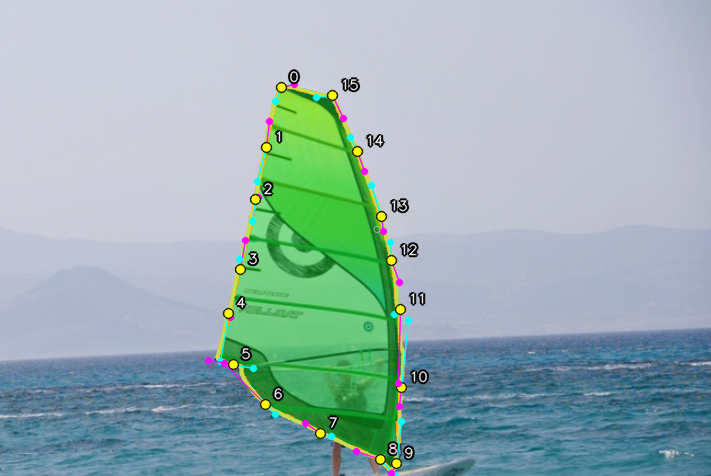}} &
\raisebox{-0.5\height}{\includegraphics[width=0.15\textwidth]{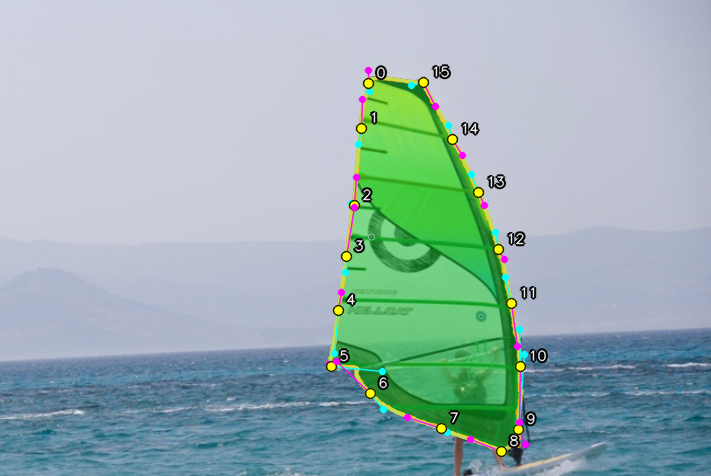}} &
\raisebox{-0.5\height}{\includegraphics[width=0.15\textwidth]{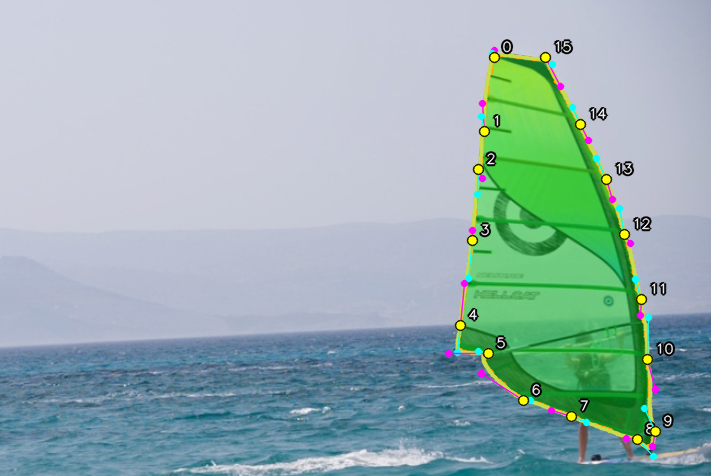}}
\\[3pt]
\rotatebox[origin=c]{90}{\textbf{Ours}} &
\raisebox{-0.5\height}{\includegraphics[width=0.15\textwidth]{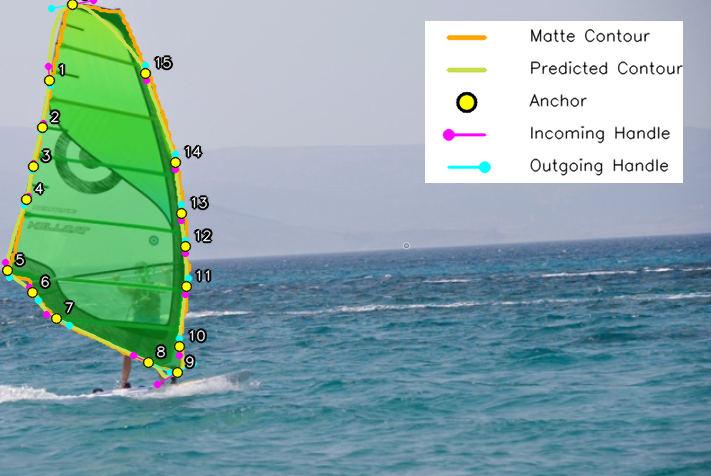}} &
\raisebox{-0.5\height}{\includegraphics[width=0.15\textwidth]{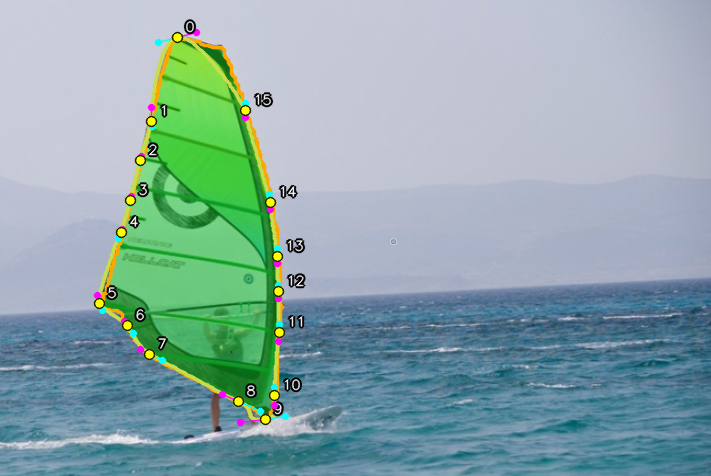}} &
\raisebox{-0.5\height}{\includegraphics[width=0.15\textwidth]{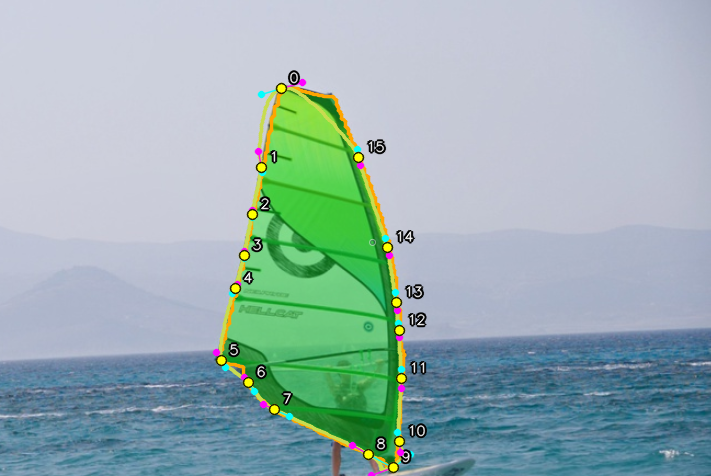}} &
\raisebox{-0.5\height}{\includegraphics[width=0.15\textwidth]{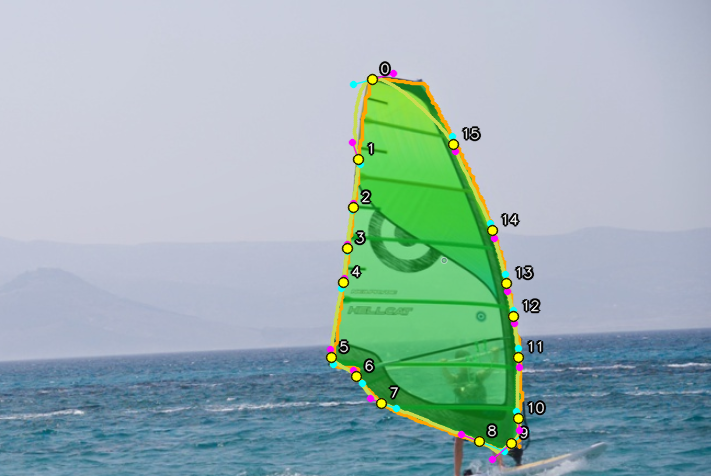}} &
\raisebox{-0.5\height}{\includegraphics[width=0.15\textwidth]{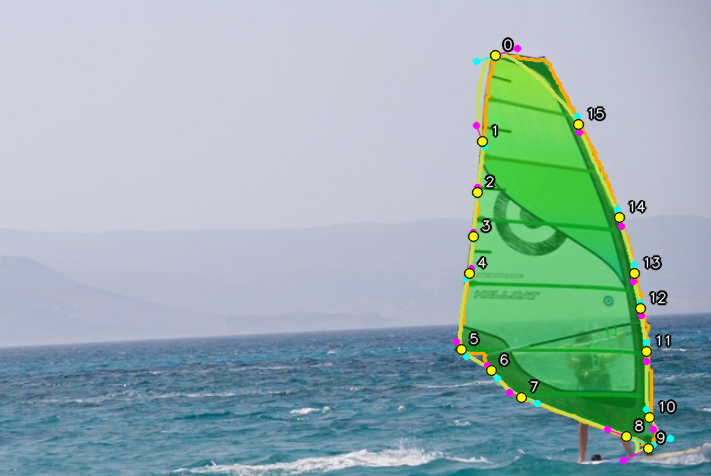}}
\end{tabular}
\caption{
Qualitative comparison with baselines on the \emph{surf} sequence from the DAVIS dataset \cite{davis2017}. Input reference matte from SAM 3 \cite{sam3} is shown in green. Frames \textcopyright\ the DAVIS authors, BSD 3-Clause license.
}
\Description{Three rows of five video frames of a surfer comparing fixed-N contour fitting, DiffVG and our method: in the two baseline rows the anchor points slide along the boundary and handles flip between frames, whereas in our row the anchors stay attached to the same boundary features and the handles rotate smoothly.}
\label{fig:qualitative_baselines}
\end{figure*}

Fig.~\ref{fig:qualitative_baselines} presents a qualitative comparison between a baseline fixed-N contour fitting, DiffVG \cite{li2020diffvg}, and our method, using the same segmentation mask extracted with SAM 3 \cite{sam3}. While all methods recover plausible per-frame contours, the temporal behaviors differ substantially. The fixed-N contour fitting matches the target masks in individual frames, but its anchor points drift back and forth along the boundary, leading to inconsistent control geometry over time. DiffVG exhibits similar behavior, with the additional issue of handle-flipping, producing unstable and difficult-to-edit splines. In contrast, our method maintains anchors that move coherently with the object contour's motion and transformation. Additionally, it rotates handles gradually in a consistent direction over time.

\begin{table*}[t]
\centering
\caption{
Quantitative comparison on the synthetic benchmark. Higher is better for IoU; lower for all others. Distances are in normalized image coordinates; Chamfer sums the mean nearest-neighbor distances in both directions. Adaptive contour fitting reports only Count-var, as its variable topology has no fixed-slot correspondence. Robustness to real promptable-segmentation noise is shown qualitatively (Figs. 1, 4).
}
\Description{Table comparing five methods on seven metrics; the full model has the best IoU, per-point jitter, direction flips and keyframes per point.}
\label{tab:quantitative_comparison}
\setlength{\tabcolsep}{4pt}
\renewcommand{\arraystretch}{1.05}
\begin{tabular}{lccccccc}
\toprule
Method & IoU $\uparrow$ & Hausdorff $\downarrow$ & Chamfer $\downarrow$ & Count-var $\downarrow$ & Per-pt jitter $\downarrow$ & Dir flips $\downarrow$ & keyframes/pt $\downarrow$ \\
\midrule
Contour fitting (adaptive) & -- & -- & -- & 1.2598 & -- & -- & -- \\
Contour fitting (fixed N) & 0.8969 & \textbf{0.0158} & 0.0119 & -- & 0.0587 & -- & 8.9811 \\
DiffVG & 0.9402 & 0.0227 & \textbf{0.0081} & -- & 0.0945 & 0.1809 & 13.0579 \\
Ours w/o Temporal & 0.9346 & 0.0208 & 0.0093 & \textbf{0.0027} & 0.0672 & 0.0217 & 9.9454 \\
Ours & \textbf{0.9423} & 0.0200 & \textbf{0.0081} & 0.0036 & \textbf{0.0519} & \textbf{0.0015} & \textbf{7.2926} \\
\bottomrule
\end{tabular}
\end{table*}

\paragraph{Quantitative Results.}

Table~\ref{tab:quantitative_comparison} shows that the two frame-wise methods, contour fitting and DiffVG, recover the segmentation silhouette with high accuracy, but their control points fluctuate across the clip, making them more difficult to edit over time. Although the non-temporal variant precisely captures the mask contour, it exhibits greater temporal jitter, more frequent direction flips, and more keyframes, indicating less stable frame-to-frame behavior. In comparison, our full model preserves strong raster accuracy while substantially improving temporal stability thanks to its temporal transformer decoder, particularly in direction flips and keyframes per point. Finally, we applied SAM 3 \cite{sam3} to the full DAVIS dataset \cite{davis2017}; however, it produced temporally stable masks for only a small fraction of the clips, so a meaningful quantitative analysis on real footage is not yet possible. We therefore demonstrate real-footage behavior qualitatively (Figs. 1 and 4) and leave a quantitative real-footage evaluation to future work.

\section{Conclusion}
\label{sec:conclusion}

We presented a matte-to-spline system built on a two-stage roto transformer for video rotoscoping. The design rests on a simple production observation: masks are becoming cheaper to obtain, but editable and stable curves are not. By predicting an ordered and temporally consistent set of anchors first and completing them into B\'ezier handles second, the system turns mask sequences into compact B\'ezier splines that are better aligned with human workflow. Because exact control-point supervision requires vector ground truth, our model is currently trained and quantitatively evaluated on synthetic data alone. Incorporating real production mattes for training and evaluation is a natural next step. Future work also includes extending the representation beyond a single closed contour to objects with holes and topology changes, and integrating the predicted splines into interactive tools so that artist edits propagate along the learned correspondences.

\bibliographystyle{ACM-Reference-Format}
\bibliography{references}


\begin{thebibliography}{16}


\ifx \showCODEN    \undefined \def \showCODEN     #1{\unskip}     \fi
\ifx \showISBNx    \undefined \def \showISBNx     #1{\unskip}     \fi
\ifx \showISBNxiii \undefined \def \showISBNxiii  #1{\unskip}     \fi
\ifx \showISSN     \undefined \def \showISSN      #1{\unskip}     \fi
\ifx \showLCCN     \undefined \def \showLCCN      #1{\unskip}     \fi
\ifx \shownote     \undefined \def \shownote      #1{#1}          \fi
\ifx \showarticletitle \undefined \def \showarticletitle #1{#1}   \fi
\ifx \showURL      \undefined \def \showURL       {\relax}        \fi
\providecommand\bibfield[2]{#2}
\providecommand\bibinfo[2]{#2}
\providecommand\natexlab[1]{#1}
\providecommand\showeprint[2][]{arXiv:#2}
\makeatletter
\@ifundefined{NAT@parse@date}{}{\let\NAT@parse@date@orig\NAT@parse@date}
\@ifundefined{NAT@parse@date}{}{\def\NAT@parse@date#1#2#3#4#5#6@@{\NAT@parse@date@orig#1#2#3#4#5#6@@\def\NAT@tempyear{0000}\def\NAT@tempexlab{{?}}\ifx\NAT@year\NAT@tempyear\ifx\NAT@exlab\NAT@tempexlab\def\NAT@date{[n.\,d.]}\else\edef\NAT@date{[n.\,d.]\NAT@exlab}\fi\fi}}
\makeatother

\bibitem[Carion et~al\mbox{.}(2025)]%
        {sam3}
\bibfield{author}{\bibinfo{person}{Nicolas Carion}, \bibinfo{person}{Laura
  Gustafson}, \bibinfo{person}{Yuan-Ting Hu}, {et~al\mbox{.}}}
  \bibinfo{year}{2025}\natexlab{}.
\newblock \bibinfo{title}{SAM 3: Segment Anything with Concepts}.
\newblock
\showeprint[arxiv]{2511.16719}~[cs.CV]


\bibitem[Douglas and Peucker(1973)]%
        {douglas1973}
\bibfield{author}{\bibinfo{person}{David~H. Douglas} {and}
  \bibinfo{person}{Thomas~K. Peucker}.} \bibinfo{year}{1973}\natexlab{}.
\newblock \showarticletitle{Algorithms for the Reduction of the Number of
  Points Required to Represent a Digitized Line or its Caricature}.
\newblock \bibinfo{journal}{\emph{Cartographica: The International Journal for
  Geographic Information and Geovisualization}} \bibinfo{volume}{10},
  \bibinfo{number}{2} (\bibinfo{year}{1973}), \bibinfo{pages}{112--122}.
\newblock
\href{https://doi.org/10.3138/FM57-6770-U75U-7727}{doi:\nolinkurl{10.3138/FM57-6770-U75U-7727}}


\bibitem[Ghebremusse(2025)]%
        {ghebremusse2025rotoshop}
\bibfield{author}{\bibinfo{person}{Sirak Ghebremusse}.}
  \bibinfo{year}{2025}\natexlab{}.
\newblock \showarticletitle{RotoShop: Automatic Dataset Rotoscoping via
  Differentiable Splining}. In \bibinfo{booktitle}{\emph{Proceedings of the
  SIGGRAPH Asia 2025 Technical Communications}} \emph{(\bibinfo{series}{SA
  Technical Communications ’25})}. \bibinfo{publisher}{ACM},
  \bibinfo{pages}{1--3}.
\newblock
\href{https://doi.org/10.1145/3757376.3771382}{doi:\nolinkurl{10.1145/3757376.3771382}}


\bibitem[Jocher et~al\mbox{.}(2026)]%
        {yolo26}
\bibfield{author}{\bibinfo{person}{Glenn Jocher}, \bibinfo{person}{Jing Qiu},
  \bibinfo{person}{Mengyu Liu}, \bibinfo{person}{Shuai Lyu},
  \bibinfo{person}{Fatih~Cagatay Akyon}, {and} \bibinfo{person}{Muhammet~Esat
  Kalfaoglu}.} \bibinfo{year}{2026}\natexlab{}.
\newblock \showarticletitle{{Ultralytics YOLO26: Unified Real-Time End-to-End
  Vision Models}}.
\newblock  (\bibinfo{year}{2026}).
\newblock
\href{https://doi.org/10.48550/arXiv.2606.03748}{doi:\nolinkurl{10.48550/arXiv.2606.03748}}


\bibitem[Li et~al\mbox{.}(2020)]%
        {li2020diffvg}
\bibfield{author}{\bibinfo{person}{Tzu-Mao Li}, \bibinfo{person}{Michal
  Luk\'{a}\v{c}}, \bibinfo{person}{Micha{\"e}l Gharbi}, {and}
  \bibinfo{person}{Jonathan Ragan-Kelley}.} \bibinfo{year}{2020}\natexlab{}.
\newblock \showarticletitle{Differentiable Vector Graphics Rasterization for
  Editing and Learning}.
\newblock \bibinfo{journal}{\emph{ACM Transactions on Graphics}}
  \bibinfo{volume}{39}, \bibinfo{number}{6} (\bibinfo{year}{2020}).
\newblock


\bibitem[Li et~al\mbox{.}(2016)]%
        {rotopp}
\bibfield{author}{\bibinfo{person}{Wenbin Li}, \bibinfo{person}{Fabio Viola},
  \bibinfo{person}{Jonathan Starck}, \bibinfo{person}{Gabriel~J. Brostow},
  {and} \bibinfo{person}{Neill D.~F. Campbell}.}
  \bibinfo{year}{2016}\natexlab{}.
\newblock \showarticletitle{Roto++: Accelerating Professional Rotoscoping Using
  Shape Manifolds}.
\newblock \bibinfo{journal}{\emph{ACM Transactions on Graphics}}
  \bibinfo{volume}{35}, \bibinfo{number}{4} (\bibinfo{year}{2016}).
\newblock
\href{https://doi.org/10.1145/2897824.2925973}{doi:\nolinkurl{10.1145/2897824.2925973}}


\bibitem[Ling et~al\mbox{.}(2019)]%
        {ling2019curvegcn}
\bibfield{author}{\bibinfo{person}{Huan Ling}, \bibinfo{person}{Jun Gao},
  \bibinfo{person}{Amlan Kar}, \bibinfo{person}{Wenzheng Chen}, {and}
  \bibinfo{person}{Sanja Fidler}.} \bibinfo{year}{2019}\natexlab{}.
\newblock \showarticletitle{Fast Interactive Object Annotation With
  Curve-{GCN}}. In \bibinfo{booktitle}{\emph{Proceedings of the IEEE/CVF
  Conference on Computer Vision and Pattern Recognition (CVPR)}}.
\newblock


\bibitem[Lu et~al\mbox{.}(2016)]%
        {lu2016coherent}
\bibfield{author}{\bibinfo{person}{Yao Lu}, \bibinfo{person}{Xue Bai},
  \bibinfo{person}{Linda Shapiro}, {and} \bibinfo{person}{Jue Wang}.}
  \bibinfo{year}{2016}\natexlab{}.
\newblock \showarticletitle{Coherent Parametric Contours for Interactive Video
  Object Segmentation}. In \bibinfo{booktitle}{\emph{Proceedings of the IEEE
  Conference on Computer Vision and Pattern Recognition (CVPR)}}.
\newblock


\bibitem[Mehl et~al\mbox{.}(2023)]%
        {mehl2023spring}
\bibfield{author}{\bibinfo{person}{Lukas Mehl}, \bibinfo{person}{Jenny
  Schmalfuss}, \bibinfo{person}{Azin Jahedi}, \bibinfo{person}{Yaroslava
  Nalivayko}, {and} \bibinfo{person}{Andr{\'e}s Bruhn}.}
  \bibinfo{year}{2023}\natexlab{}.
\newblock \showarticletitle{Spring: A High-Resolution High-Detail Dataset and
  Benchmark for Scene Flow, Optical Flow and Stereo}. In
  \bibinfo{booktitle}{\emph{Proceedings of the IEEE/CVF Conference on Computer
  Vision and Pattern Recognition (CVPR)}}. \bibinfo{pages}{4981--4991}.
\newblock


\bibitem[Miksik et~al\mbox{.}(2016)]%
        {miksik2016roam}
\bibfield{author}{\bibinfo{person}{Ondrej Miksik},
  \bibinfo{person}{Juan{-}Manuel P{\'e}rez{-}R{\'u}a}, \bibinfo{person}{Philip
  H.~S. Torr}, {and} \bibinfo{person}{Patrick P{\'e}rez}.}
  \bibinfo{year}{2016}\natexlab{}.
\newblock \showarticletitle{{ROAM:} a Rich Object Appearance Model with
  Application to Rotoscoping}.
\newblock \bibinfo{journal}{\emph{CoRR}}  \bibinfo{volume}{abs/1612.01495}
  (\bibinfo{year}{2016}).
\newblock
\showeprint[arxiv]{1612.01495}


\bibitem[Nam et~al\mbox{.}(2021)]%
        {nam2021polygonal}
\bibfield{author}{\bibinfo{person}{Gunhee Nam}, \bibinfo{person}{Miran Heo},
  \bibinfo{person}{Seoung~Wug Oh}, \bibinfo{person}{Joon-Young Lee}, {and}
  \bibinfo{person}{Seon~Joo Kim}.} \bibinfo{year}{2021}\natexlab{}.
\newblock \showarticletitle{Polygonal Point Set Tracking}. In
  \bibinfo{booktitle}{\emph{Proceedings of the IEEE/CVF Conference on Computer
  Vision and Pattern Recognition (CVPR)}}. \bibinfo{pages}{5569--5578}.
\newblock


\bibitem[{OpenClipart}(2026)]%
        {openclipart}
\bibfield{author}{\bibinfo{person}{{OpenClipart}}.}
  \bibinfo{year}{2026}\natexlab{}.
\newblock \bibinfo{title}{OpenClipart}.
\newblock \bibinfo{howpublished}{\texttt{https://openclipart.org/}}.
\newblock
\newblock
\shownote{Accessed: 2026-06-06}.


\bibitem[Peng et~al\mbox{.}(2020)]%
        {peng2020deepsnake}
\bibfield{author}{\bibinfo{person}{Sida Peng}, \bibinfo{person}{Wen Jiang},
  \bibinfo{person}{Huaijin Pi}, \bibinfo{person}{Xiuli Li},
  \bibinfo{person}{Hujun Bao}, {and} \bibinfo{person}{Xiaowei Zhou}.}
  \bibinfo{year}{2020}\natexlab{}.
\newblock \showarticletitle{Deep Snake for Real-Time Instance Segmentation}. In
  \bibinfo{booktitle}{\emph{IEEE/CVF Conference on Computer Vision and Pattern
  Recognition (CVPR)}}.
\newblock


\bibitem[Pont-Tuset et~al\mbox{.}(2017)]%
        {davis2017}
\bibfield{author}{\bibinfo{person}{Jordi Pont-Tuset}, \bibinfo{person}{Federico
  Perazzi}, \bibinfo{person}{Sergi Caelles}, \bibinfo{person}{Pablo
  Arbel\'aez}, \bibinfo{person}{Alexander Sorkine-Hornung}, {and}
  \bibinfo{person}{Luc {Van Gool}}.} \bibinfo{year}{2017}\natexlab{}.
\newblock \showarticletitle{The 2017 DAVIS Challenge on Video Object
  Segmentation}.
\newblock \bibinfo{journal}{\emph{arXiv:1704.00675}} (\bibinfo{year}{2017}).
\newblock


\bibitem[Stringer et~al\mbox{.}(2020)]%
        {stringer2020rotomation}
\bibfield{author}{\bibinfo{person}{Jeff Stringer}, \bibinfo{person}{Narayan
  Sundararajan}, \bibinfo{person}{James Pina}, \bibinfo{person}{Swarnendu Kar},
  \bibinfo{person}{Nadine~L. Dabby}, \bibinfo{person}{Adelle Lin},
  \bibinfo{person}{Luis Bermudez}, {and} \bibinfo{person}{Sara Hilmarsdottir}.}
  \bibinfo{year}{2020}\natexlab{}.
\newblock \showarticletitle{Rotomation: {AI} Powered Rotoscoping at {LAIKA}}.
  In \bibinfo{booktitle}{\emph{ACM SIGGRAPH 2020 Talks}}
  \emph{(\bibinfo{series}{SIGGRAPH ’20})}. \bibinfo{publisher}{ACM},
  \bibinfo{pages}{1--2}.
\newblock
\href{https://doi.org/10.1145/3388767.3407315}{doi:\nolinkurl{10.1145/3388767.3407315}}


\bibitem[{SVG Repo}(2026)]%
        {svgrepo}
\bibfield{author}{\bibinfo{person}{{SVG Repo}}.}
  \bibinfo{year}{2026}\natexlab{}.
\newblock \bibinfo{title}{SVG Repo}.
\newblock \bibinfo{howpublished}{\texttt{https://www.svgrepo.com/}}.
\newblock
\newblock
\shownote{Accessed: 2026-06-06}.


\end{thebibliography}

\end{document}